\documentclass[conference]{IEEEtran}
\usepackage[T1]{fontenc}
\IEEEoverridecommandlockouts
\usepackage{amsmath,amssymb}
\usepackage{newtxtext,newtxmath}
\usepackage{graphicx}
\usepackage{microtype}
\usepackage{booktabs}
\usepackage{multirow}
\usepackage[draft,bookmarks=false]{hyperref}
\usepackage{cite}
\hypersetup{
  pdftitle={Global Fidelity Hides Queue Churn: Evaluating Compressed Tree Ensembles for Retrospective Fraud Review},
  pdfauthor={Zhaoyi Li, Chuhong Xu, Hang Xiao, Kainan Zhou, Lu Yi, Janet Sung, Gangzhen Qian}
}
\usepackage{tikz}
\usetikzlibrary{positioning,calc,arrows.meta}

\newlength{\paperauthorwidth}
\newcommand{\paperauthor}[4]{%
  \begin{minipage}[t]{\paperauthorwidth}\centering
  {\fontsize{11}{13.2}\selectfont #1\par}
  \vspace{2pt}
  {\normalfont\fontsize{10}{12}\selectfont
  \textit{#2}\par
  #3\par #4\par}
  \end{minipage}}

\begin{document}
\raggedbottom

\title{Global Fidelity Hides Queue Churn:\\ Evaluating Compressed Tree Ensembles\\ for Retrospective Fraud Review}

\author{\begin{tabular}{@{}c@{}c@{}c@{}c@{}}
\paperauthor{Zhaoyi Li}{Independent Researcher}{Mountain View, USA}{lzy9776@gmail.com} &
\paperauthor{Chuhong Xu}{Sony Corporation of America}{San Jose, USA}{chuhong.xu@sony.com} &
\paperauthor{Hang Xiao}{Fortinet, Inc.}{Sunnyvale, USA}{xhang@fortinet.com} &
\paperauthor{Kainan Zhou}{Google LLC}{Mountain View, USA}{zhoumark@google.com}\\
\noalign{\vskip12pt}
\multicolumn{4}{c}{%
\paperauthor{Lu Yi}{Google LLC}{Mountain View, USA}{annabelyi@google.com}%
\paperauthor{Janet Sung}{Google LLC}{Mountain View, USA}{janetsung@google.com}%
\paperauthor{Gangzhen Qian}{Google LLC}{Mountain View, USA}{irisqian@google.com}}
\end{tabular}}


\IEEEpubid{\parbox{\textwidth}{\centering\fontsize{5.5}{6.4}\selectfont
\copyright\ 2026 IEEE. Personal use of this material is permitted. Permission
from IEEE must be obtained for all other uses, in any current or future media,
including reprinting/republishing this material for advertising or promotional
purposes, creating new collective works, for resale or redistribution to
servers or lists, or reuse of any copyrighted component of this work in other
works.}}

\maketitle

\begin{abstract}
Fraud systems compress boosted tree ensembles to reduce scoring cost, but analysts
can review only a small fraction of incoming transactions. Compression is often
assessed by label agreement or the area under the receiver operating characteristic
curve (AUC), neither of which directly measures changes in the cases sent for review.
We compare seven compression strategies on retrospective e-commerce and card-transaction windows
using queue fidelity (QF): the fraction of the original review queue retained at a
fixed capacity. On the first chronological split, truncated models retain at least
98.7\% label agreement while changing up to 52\% of review cases; a second split
shows changes of up to 68\%. Nine full models retrained with different seeds change
about 3\% of the e-commerce queue and 13\% of the card queue without compression.
Distillation generally preserves more cases at small model sizes; retained trees
or small retrained models lead at larger sizes. In an exploratory selection
analysis, adding QF to conventional model selection changed the chosen model in 39 of
48 dependent comparisons. Later-window QF rose in 31 of them, significantly in 22 under
unadjusted pointwise 95\% intervals, and fell in 7, never significantly; 16 of the 39
changed choices used larger models. Recall non-inferiority held in all 17 changed
e-commerce comparisons but in only 7 of 22 on the card data. Exact-QF tree selection generally keeps more of the later queue than a smooth
surrogate fitted on sampled rows. These findings support reporting queue overlap,
fraud recall, scoring cost, and retraining variation when compressing fraud models.
\end{abstract}


\section{Introduction}

Card-fraud systems score incoming transactions and send a small fraction for
investigation~\cite{dalpozzolo2018realistic}. As traffic grows, the cost of scoring
each transaction matters, but reducing that cost does not increase the number of
cases analysts can review. We use the Light Gradient Boosting Machine (LightGBM)
library to study \mbox{compressed ensembles under both constraints.}

Analysts can investigate only a fraction $q$ of traffic. Their workload is therefore
the top-$q$ transactions in a closed review window in our evaluation. A compressed model may predict the
same classes while changing the order of scores within each class and, with it,
the cases sent for review. AUC evaluates ranking across the window rather than
\mbox{which transactions enter the review queue.}

We evaluate how compression changes this workload, alongside its effect on scoring
cost and fraud recall. The deployment question is which cases survive when
inference and review budgets are limited. We study retrospective windows, not
an online queueing policy. We report four main findings:
\begin{enumerate}
  \setlength{\itemsep}{2pt}\setlength{\parsep}{0pt}
  \item \textbf{Queue churn despite high label agreement.} We measure QF, the normalized overlap between the
  compressed and the original review queues at a fixed capacity. On the first
  chronological origin, truncated models keep at least 98.7\% label agreement while up
  to 52\% of the analysts' cases change. Neither label agreement nor AUC directly
  \mbox{tests membership at the queue boundary.}
  \item \textbf{A retraining reference.} Nine full teachers that differ only in their
  random seed show how much the queue moves when nothing is compressed.
  \item \textbf{A two-dataset, two-origin resource-aware benchmark} of seven
  strategies, including the ranking-aware pruning method CLEaVER, with paired
  bootstrap contrasts and per-call latency. Distillation generally leads at small
  sizes in the main benchmark; at a few hundred trees, retained trees or small
  retrained models lead.
  \item \textbf{Exploratory selection and ablation analyses.} Adding QF to
  conventional model selection raised later-window QF in 31 of the 39 changed
  choices, significantly in 22 under unadjusted pointwise intervals; 16 of these
  choices used larger models. Recall non-inferiority held in 17/17 changed
  e-commerce comparisons but only 7/22 card comparisons. Ablations locate where our
  surrogate-based tree selection loses queue fidelity.
\end{enumerate}
The contribution is an empirical evaluation of compression at the review queue.
QF uses established top-$k$ overlap, and the timing experiments measure scoring
cost only.

\section{Problem Formulation}
\begin{figure}[t]
\centering
\begin{tikzpicture}[
  font=\scriptsize, node distance=3mm and 4.5mm,
  box/.style={draw=black!55, rounded corners=1.5pt, align=center, inner sep=2.5pt, minimum height=6.5mm},
  arr/.style={-{Stealth[length=1.6mm]}, draw=black!60}]
\node[box, text width=13mm] (w) {Window $W$};
\node[box, right=of w, yshift=6mm, text width=20mm] (f) {Teacher $F$\\1{,}000 trees};
\node[box, right=of w, yshift=-6mm, text width=20mm] (g) {Compressed $G$\\$k$ trees};
\node[box, right=of f, text width=16mm, fill=black!4] (qf) {$Q_q(F)$\\top $\lceil q|W|\rceil$};
\node[box, right=of g, text width=16mm, fill=black!4] (qg) {$Q_q(G)$\\top $\lceil q|W|\rceil$};
\node[box, draw=black!80, inner sep=3pt, anchor=north east] (m) at ($(qg.south east)+(5mm,-5mm)$)
  {$\mathrm{QF}_q=|Q_q(G)\cap Q_q(F)|\,/\,|Q_q(F)|$};
\draw[arr] (w) -- (f); \draw[arr] (w) -- (g);
\draw[arr] (f) -- (qf); \draw[arr] (g) -- (qg);
\draw[arr] (qf.east) -- ++(2.5mm,0) coordinate (c) -- (c |- m.north);
\draw[arr] (qg.south) -- (qg.south |- m.north);
\end{tikzpicture}
\caption{Queue fidelity compares the review queues selected at capacity $q$ from
the same window under the teacher and under the compressed model. Global checks
such as label agreement and AUC are computed over all of $W$ and can move little
while the queue changes.}
\label{fig:schematic}
\end{figure}
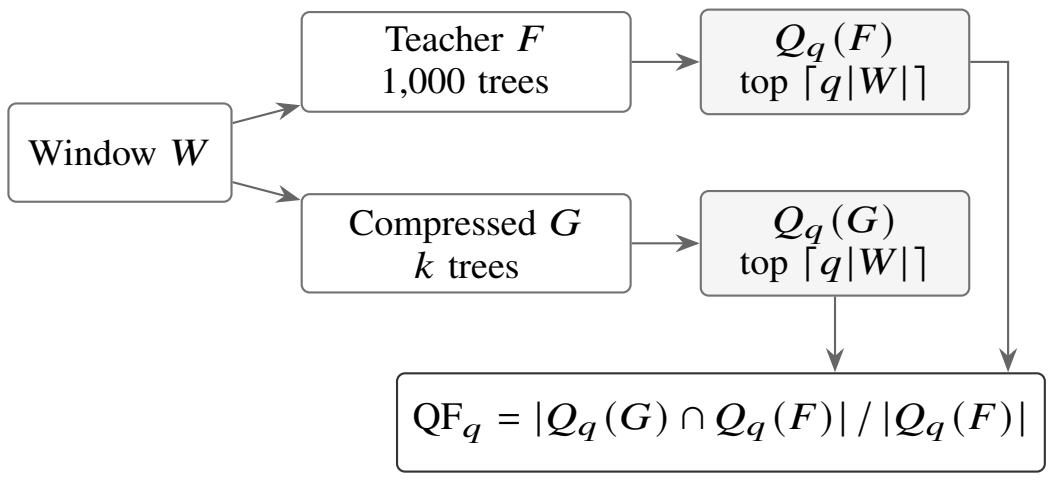

Let $F(x)=\sum_{t=1}^{T} f_t(x)$ be a trained boosted ensemble (the
\emph{teacher}) with raw margin output. For a window $W$ of transactions and a
review capacity $q\in(0,1)$, the \emph{queue} is
\begin{equation}
Q_q(F,W)=\operatorname{top}_{\lceil q|W|\rceil}(W;F),
\end{equation}
the set of the $\lceil q|W|\rceil$ transactions in $W$ with the largest $F(x)$, ties
broken by arrival order. A compressed model $G$ is
either a possibly re-weighted tree subset or a small student ensemble. Its
QF measures \mbox{the fraction of shared review cases:}
\begin{equation}
\mathrm{QF}_q(G;W)=\frac{|Q_q(G,W)\cap Q_q(F,W)|}{|Q_q(F,W)|}.
\end{equation}
Both queues have the same size, so $\mathrm{QF}=1$ means identical queue
membership. If $K=|Q_q(F,W)|$ and $m$ teacher cases leave, $m$ new cases enter:
$1-\mathrm{QF}=m/K$, while the symmetric difference has $2m$ cases.
QF needs no labels (Fig.~\ref{fig:schematic}).
Top-$k$ list comparison is an established problem~\cite{fagin2003topk}.
Here, set overlap measures whether two models send the same transactions
to the analysts, regardless of how they rank the remaining cases.

Using eventual labels for evaluation only, we also report the change relative to
the teacher in Precision@$q$ ($\Delta$Prec.), Recall@$q$ ($\Delta$Rec.), and the
fraction of fraud amount captured ($\Delta$Value), all in percentage points (pp). Cost is the
number of trees $k$ and the 50th- and 99th-percentile per-call latency (p50 and
p99; Section~\ref{sec:setup}); node counts and serialized sizes are in the resource ledger.

To show why QF is needed, we also report two standard fidelity metrics:
\emph{class agreement}, the fraction of transactions with the same label at
probability $0.5$ (raw margin $0$), and the change in AUC relative to the teacher.

\section{Methods}
\label{sec:methods}

Tree-subset scores sum selected columns of $C_{it}=f_t(x_i)$, the precomputed
output matrix for the selection window.

\textbf{Queue-agnostic baselines.}
\emph{Truncation} keeps the first $k$ boosting rounds, the natural baseline for
boosting.
\emph{Small from scratch} retrains a $k$-tree model on the labels.
\emph{AUC-greedy} uses all selection-window frauds and a fixed, uniformly sampled
set of up to 5{,}000 non-frauds per seed; tied tree objectives favor the lowest index.
\emph{Plain distillation} transfers teacher outputs to a smaller
model~\cite{hinton2015distilling}; our $k$-tree regressor fits the teacher margin
with uniform row weights. We scale student learning rates to
$\min(0.3,\,0.02\cdot 1000/k)$, retaining comparable shrinkage.

\textbf{CLEaVER (published, ranking-aware).} We reimplement CLEaVER from its
description~\cite{lucchese2016cleaver}. It uses Quality-Loss pruning, the
strategy the authors found most consistent. Tree $t$ is scored by the quality
lost when it is removed, and the $T-k$ least harmful trees are dropped. A greedy
line search then reweights the remaining trees: each axis is searched over
$\sigma=20$ points in $[w_t-\omega,w_t+\omega]$ (negative weights excluded), and a
step in $[0,1]$ is taken along the resulting direction, with $\omega=2$ shrunk by
$\eta=0.95$ per iteration. We use these published search settings and stop after 20
iterations without validation improvement (at most 100). Following our protocol, the
first half of the selection window tunes and its second half validates. We use two
quality measures: normalized discounted cumulative gain (NDCG) at the queue depth
with fraud labels (\emph{CLEaVER-NDCG}, the
analogue of the paper's NDCG@10), and QF to the teacher (\emph{CLEaVER-QF}).
\mbox{We fix the size for each comparison.}

\textbf{Queue-fidelity greedy selection (QFS).}
On the selection window $W$, QFS fixes a region $R$: the teacher's top
$\min(5K,|W|)$ rows, with $K=\lceil q|W|\rceil$, plus up to 20{,}000 remaining
rows sampled uniformly without replacement. The seeded sample is reused along
the path. For each unselected tree $t$, the candidate scores are
$s_i^{(t)}=\sum_{j\in S}C_{ij}+C_{it}$ for $i\in R$. QFS adds the tree maximizing
\begin{equation}
\sum_{i\in Q_q(F,W)}
\operatorname{sigmoid}\!\left(\frac{s_i^{(t)}-\theta_t}{\tau_t}\right),
\end{equation}
where $\theta_t$ is the $K$-th largest candidate score in $R$ and
$\tau_t=0.05\,\operatorname{std}_{i\in R}(s_i^{(t)})+10^{-12}$ (population
standard deviation). Both are recomputed for every candidate. The sigmoid
argument is clipped to $[-50,50]$; tied objectives favor the lowest tree index.
One path to 400 trees yields all sizes. The reweighted variant minimizes
$\|C_{\mathrm{top},S}w-F_{\mathrm{top}}\|_2^2+\|w-\mathbf{1}\|_2^2$
on the teacher's top $5K$ rows, with no intercept or weight-sign constraint.

\textbf{Queue-weighted distillation (QWD).}
QWD trains the same student as plain distillation, but with sample weight
$w(x)=1+\lambda\,\mathbb{1}[\mathrm{rank}_F(x)\le 5\lceil q|W|\rceil]$ on the
training window. $\lambda\in\{10,100\}$ is chosen per capacity on the selection window.

\section{Experimental Setup}
\label{sec:setup}

\textbf{Data.} All splits are chronological, and the time stamp is the split
key, never a feature. Subset and reweighting choices, and QWD's $\lambda$, use the
selection window; student weights use the training window. Test labels and scores
do not enter these fitting routines. Prior inspection of the test windows makes
the later selection analysis exploratory rather than confirmatory.
\begin{itemize}
  \item \emph{E-commerce data.} The Institute of Electrical and Electronics
  Engineers Computational Intelligence Society (IEEE-CIS) fraud-detection
  dataset~\cite{ieeecis2019} contains 590{,}540 e-commerce
  transactions over 182 days, with a fraud rate of 3.50\% and 391 features. Categorical columns are
  integer-coded and treated as numeric inputs, with a vocabulary fitted on the training window only (unseen values
  would become missing; none occur in the later windows). Missing values are kept. Days $[0,90)$ form the training window (315{,}927
  transactions, 10{,}702 frauds), $[90,120)$ the selection window (98{,}615; 3{,}898), and
  $[120,182]$ the test window (175{,}998; 6{,}063).
  \item \emph{Card data.} The Universit\'e libre de Bruxelles (ULB)/Worldline
  transactions are documented by OpenML 1597~\cite{ulbopenml}, whose record requests
  attribution to Dal Pozzolo et al.~\cite{dalpozzolo2015calibrating}. These are 284{,}807
  transactions over two days, with a fraud rate of 0.173\%. The 29 features are
  the amount and 28 components from principal component analysis (PCA).
  We split at the 60\% and 75\% time quantiles into training (170{,}882; 360
  frauds), selection (42{,}723; 38), and test (71{,}202; 94). One moved fraud
  therefore changes first-origin test recall by 1.06 percentage points (pp).
\end{itemize}

Queues are formed after each selection or test window closes, using its eventual
transaction count; the first IEEE-CIS test queue spans 62 days, not a fixed daily
investigator headcount or an online scheduling simulation.

\textbf{Second chronological origin.} As a complementary temporal check, we repeat
the main-capacity grid (all methods, all
sizes, three seeds, including CLEaVER) on a second split. On IEEE-CIS it trains
on days $[30,120)$ (280{,}203 transactions, 11{,}199 frauds), selects on
$[120,150)$ (83{,}571; 2{,}850), and tests on $[150,182]$ (92{,}427; 3{,}213). On
ULB it trains on the first 45\% of rows (128{,}159; 260), selects on the next 15\%
(42{,}723; 100), and tests on the following 15\% (42{,}723; 38). The two origins
are not independent: the IEEE-CIS test windows overlap on days 150--182, and the
second ULB test window is the first origin's selection window.

\textbf{Capacities and grid.} We use $q\in\{0.5,1,2,5\}\%$ for IEEE-CIS (main
setting $1\%$) and $q\in\{0.25,0.5,1,2\}\%$ for ULB (main $0.5\%$, about three times
its fraud rate). Both grids were fixed before any test data was read. The model sizes are
$k\in\{10,25,50,100,200,400\}$, and the stochastic components (guard sample,
AUC negatives, student bagging) use three seeds. The deterministic CLEaVER runs
use only each dataset's main review capacity.

\textbf{Teachers.} We treat a LightGBM~\cite{ke2017lightgbm} ensemble with 1{,}000
trees as a fixed compression reference, not an optimal resource allocation. It uses 31 leaves,
learning rate 0.02, row and feature subsampling 0.8, and $\ell_2$ regularization 1.0,
identical on both datasets. A separate train-internal pilot fits on the first
80\% of the training window. Its area under the precision--recall curve (AUPRC)
on the remaining 20\% rises from 0.564 (100
trees) to 0.625 (1{,}000) on IEEE-CIS, but is already flat on ULB (0.854 at 100,
0.859 at 1{,}000). Smaller models trained from scratch and truncation are therefore
explicit comparators. Nine additional teachers provide the retraining reference
and \mbox{vary only the subsampling seed;} they do not vary tree count, depth,
leaf count, learning rate, or regularization.

\textbf{Latency.} Every model, including weighted subsets (weights folded into
leaf values), is exported to one binary format and timed by the same C evaluator
(\texttt{-O2}), single threaded, at batch size 1, on 10{,}000 test transactions.
After one untimed warm-up pass, five independent passes time every call
separately. We report p50 and p99 over the resulting 50{,}000 calls. Each run is
checked to reproduce LightGBM's margins to within $10^{-5}$; the observed maximum
error is $4.5\times10^{-7}$. This is a warm-cache microbenchmark on an otherwise idle
laptop (Intel Core i7-9750H, 16 gigabytes of memory, macOS). It measures scoring cost only, not
service latency, queueing, or cold-cache behavior. Repeating the benchmark moved the median
model's p50 by 0.3\,$\mu$s and its p99 by 1.2\,$\mu$s (15\%), up to 40\,$\mu$s for large
models; p99 differences of that size are noise.

\textbf{Uncertainty.} For seeded methods we report the mean and the range over seeds.
For test-window QF, $\Delta$Rec., and $\Delta$Prec.\ we use a non-overlapping block
bootstrap. The test window is cut into fixed 1-day blocks (62 on IEEE-CIS) or
30-minute blocks (19 on ULB), and whole blocks are resampled with replacement
(1{,}000 replicates). Intervals are conditional on the fitted models (seed 0): they
do not include teacher-training or data-source uncertainty. We check sensitivity to
block length (1, 3, 7 days; 30, 60, 120 minutes). Method comparisons use
paired differences on identical replicates, per student seed.

\textbf{Ties.} Evaluation, CLEaVER's objectives, bootstrap replicates, and model
selection use the same exact-$K$ rule: the top $\lceil q|W|\rceil$
scores, ties broken by arrival order, in a bootstrap replicate by position in the
resampled window. Unit tests cover boundary ties, all-equal scores, and repeated rows.
Boundary ties are rare but real: the $K$-th and $(K{+}1)$-th scores coincide in 42 of 872
model--window pairs. Replacing an earlier $\geq$-threshold CLEaVER-QF objective and
arbitrary bootstrap tie order with this rule changed CLEaVER's test QF by $-0.9$ to
$+1.1$ points and other interval bounds by at most 0.03 points.

\textbf{Reproducibility.} A public artifact package accompanies the paper with pinned
requirements and training, selection, bootstrap, latency, and exhibit runners. It
also holds aggregate results, settings, ledgers, checksums, and a lightweight verifier.
Local queue-index checks
reproduce all 1{,}044 main-capacity QF values; the released verifier checks overlap
arithmetic and selection summaries, not fresh training, resampling, label metrics,
or timing. Raw data remain with the cited providers; acquisition dates and historical
label-availability times were not recorded.

\section{Results}

\subsection{Global fidelity hides queue churn}

\begin{figure}[t]
\centering
\includegraphics[width=\columnwidth]{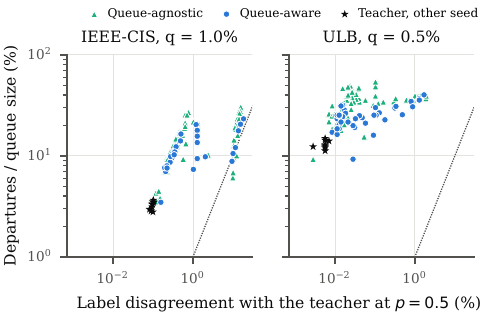}
\caption{Label disagreement at $p=0.5$ against the share of queue cases
that change, on the test window at the main capacity (log--log). Triangles and
circles are compressed models (all methods except re-weighted QFS, all sizes and
seeds; circles optimize a queue-level target). Stars are the nine full teachers
retrained with other seeds. Points with zero disagreement are drawn at
$10^{-3}\%$. The dotted line is $y=x$. The axes use different denominators:
all transactions for label disagreement, queue size for turnover; their ratio
is a ratio of rates, not a ratio of case counts.}
\label{fig:degeneracy}
\end{figure}

Figure~\ref{fig:degeneracy} compares changes in predicted labels with changes in
review cases. Label disagreement divides changed labels by all transactions;
queue turnover divides departing cases by queue size. Some tree subsets chosen by AUC-greedy,
QFS, or CLEaVER-NDCG also shift the margin scale: label disagreement reaches
18\%, and six plotted models fall below the diagonal.
On IEEE-CIS, truncation to 10 trees agrees with the teacher on 98.7\% of
test labels, yet only 81.3\% of the 1\% queue survives. It also loses 0.054 AUC,
so the ranking loss is also substantial. On ULB, 10-tree truncation agrees on 99.9\%
of labels and loses only 0.004 AUC, but keeps 51.5\% of the 0.5\% queue. A compression
report based only on label agreement or AUC can therefore overlook
\mbox{substantial changes in the review workload.}

\begin{table}[t]
\centering
\caption{Teacher queue boundaries on the test window. $|Q|$ is queue size, and
``$p$ at boundary'' is the last queued transaction's probability. The final
column is the test share assigned to the positive class ($p\geq0.5$).}
\label{tab:boundary}
\scriptsize
\setlength{\tabcolsep}{3pt}
\begin{tabular}{lrrrrr}
\toprule
Data & $q$ (\%) & $|Q|$ & $p$ at boundary & Prec.@$q$ (\%) & $p\geq0.5$ (\%) \\
\midrule
\multirow{4}{*}{IEEE-CIS} & 0.5 & 880 & 0.9388 & 93.3 & \multirow{4}{*}{1.28} \\
 & 1 & 1,760 & 0.7085 & 87.8 &  \\
 & 2 & 3,520 & 0.2590 & 67.4 &  \\
 & 5 & 8,800 & 0.0823 & 38.5 &  \\
\midrule
\multirow{4}{*}{ULB} & 0.25 & 179 & 0.0020 & 42.5 & \multirow{4}{*}{0.10} \\
 & 0.5 & 357 & 0.0005 & 22.4 &  \\
 & 1 & 713 & 0.0002 & 11.5 &  \\
 & 2 & 1,425 & 0.0001 & 5.8 &  \\
\bottomrule
\end{tabular}

\end{table}

\textbf{Label agreement tests a different boundary.}
Label disagreement counts transactions whose predicted label at $p=0.5$ changes.
Queue turnover counts transactions that cross the queue boundary, the score of the
$\lceil q|W|\rceil$-th transaction. The two coincide only if the queue happens to
end near $p=0.5$. Table~\ref{tab:boundary} shows how far apart they usually are.
On ULB the teacher assigns $p\geq0.5$ to only 0.10\% of test transactions, while
the 0.5\% queue ends at $p=0.0005$, three orders of magnitude lower. Label agreement
registers a queue change only when a transaction also crosses $p=0.5$, which most
queue changes do not. On IEEE-CIS the queue boundary
moves from $p=0.94$ at $q=0.5\%$ to $p=0.08$ at $q=5\%$ and passes $0.5$ only
near $q\approx1.3\%$, the share of transactions at $p\geq0.5$. AUC averages over
all pairs of fraud and non-fraud transactions, most of them far from the queue
boundary. Its value can thus change little despite large queue churn.

\subsection{A retraining reference}

Predictive multiplicity allows similarly accurate models to disagree on individual
cases, including in gradient boosting~\cite{hsu2024rashomongb}.
We measure this at the queue with nine additional teachers that differ only in the
random seed of row and feature subsampling. They change
2.8--3.6\% of the IEEE-CIS test queue (QF 96.4--97.2\% at $q=1\%$). They agree with the
reference teacher on at least 99.9\% of labels and change AUC by at most 0.002. On ULB
the same retraining moves 11.2--14.8\% of the queue (QF 85.2--88.8\% at $q=0.5\%$),
with label agreement of at least 99.99\%. Seven teachers recover the reference
number of frauds; recall differs by at most two cases (0 to $+2.1$ points).

The retraining range provides a reference for compression-induced churn (gray bands in
Figs.~\ref{fig:pareto} and~\ref{fig:capacity}). It is descriptive: nine seeds give
neither a noise distribution nor an equivalence test. On IEEE-CIS the best 100-tree model changes 9.3\% of the queue (QWD, mean
over seeds), about three times the mean retraining change of 3.2\%. Only three
400-tree models come within one point of the range: CLEaVER-QF (96.5\%, inside it), small
from scratch (96.1\%), and truncation (95.7\%). On ULB, truncation and CLEaVER-QF at 400
trees (both 90.8\%) lie above the range, which is possible because they share
the teacher's seed and most of its trees. At 100 trees the best ULB model (plain
distillation, 79.5\%) produces about 1.6 times the queue churn seen after retraining.

\subsection{Queue fidelity under inference constraints}

\begin{figure*}[t]
\centering
\includegraphics[width=\textwidth]{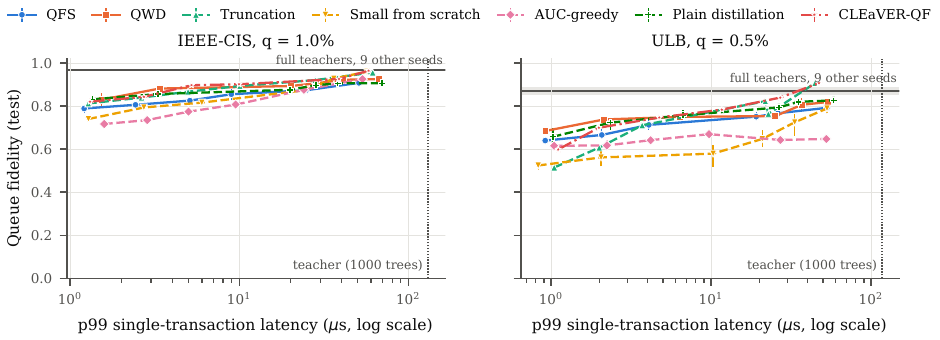}
\caption{Queue fidelity on the test window against measured p99 scoring cost at
the main capacity. Latency is the warm-cache, single-thread, batch-size-1 C
microbenchmark for a seed-0 fitted model, not online service latency. Points are
$k\in\{10,25,50,100,200,400\}$ (re-weighted QFS and CLEaVER-NDCG omitted); stochastic
QF points are three-seed means with ranges, and deterministic methods appear once.
The gray band and line summarize nine full teachers against the fixed reference;
they are descriptive, not a confidence interval or acceptance threshold.}
\label{fig:pareto}
\end{figure*}

\begin{figure*}[t]
\centering
\includegraphics[width=\textwidth]{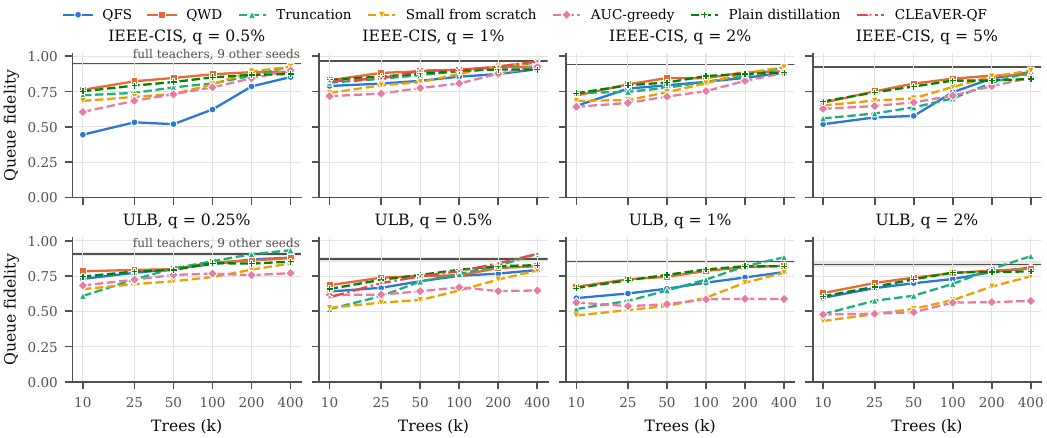}
\caption{First-origin test-window queue fidelity against model size for every
capacity (mean over seeds). CLEaVER is run at the main capacity only ($q=1\%$ on
IEEE-CIS, $0.5\%$ on ULB). Gray bands as in Fig.~\ref{fig:pareto}.}
\label{fig:capacity}
\end{figure*}

\begin{table}[t]
\centering
\caption{Paired main-capacity test contrasts. $\Delta$ is
method A minus method B for each of the three student seeds (mean and range, in
points). ``$+/-$'' counts seeds whose paired 95\% block-bootstrap interval lies
entirely above / below zero. Dist., Trunc., and CLV-QF denote plain distillation,
truncation, and CLEaVER-QF.
\mbox{Truncation and CLEaVER-QF are deterministic methods.}}
\label{tab:contrasts}
\scriptsize
\setlength{\tabcolsep}{2.6pt}
\begin{tabular}{llrrrcrc}
\toprule
 & & & \multicolumn{3}{c}{$\Delta$QF (pp)} & \multicolumn{2}{c}{$\Delta$Rec. (pp)} \\
\cmidrule(lr){4-6}\cmidrule(lr){7-8}
 & Contrast & $k$ & mean & min, max & $+/-$ & mean & $+/-$ \\
\midrule
\multirow{8}{*}{\rotatebox{90}{IEEE-CIS}} & QWD $-$ Dist. & 25 & 2.5 & 1.3, 3.9 & 2/0 & 0.19 & 1/0 \\
 & QWD $-$ Dist. & 100 & 0.9 & 0.2, 1.3 & 0/0 & -0.01 & 0/0 \\
 & Dist. $-$ Trunc. & 25 & 1.7 & 0.9, 2.9 & 1/0 & 0.72 & 2/0 \\
 & Dist. $-$ Trunc. & 100 & 0.4 & -0.4, 0.9 & 0/0 & 0.31 & 1/0 \\
 & QWD $-$ Trunc. & 25 & 4.2 & 3.7, 4.7 & 3/0 & 0.91 & 2/0 \\
 & QWD $-$ Trunc. & 100 & 1.3 & 0.7, 1.9 & 2/0 & 0.30 & 1/0 \\
 & QWD $-$ CLV-QF & 25 & 3.9 & 3.4, 4.4 & 3/0 & 0.86 & 2/0 \\
 & QWD $-$ CLV-QF & 100 & 0.5 & -0.1, 1.1 & 0/0 & 0.25 & 0/0 \\
\midrule
\multirow{8}{*}{\rotatebox{90}{ULB}} & QWD $-$ Dist. & 25 & 1.5 & -2.5, 6.7 & 1/0 & 0.35 & 0/0 \\
 & QWD $-$ Dist. & 100 & -4.0 & -4.5, -3.6 & 0/1 & 0.00 & 0/0 \\
 & Dist. $-$ Trunc. & 25 & 11.6 & 8.1, 13.4 & 3/0 & -2.48 & 0/0 \\
 & Dist. $-$ Trunc. & 100 & 3.0 & 2.2, 4.2 & 0/0 & -1.77 & 0/0 \\
 & QWD $-$ Trunc. & 25 & 13.1 & 10.6, 14.8 & 3/0 & -2.13 & 0/0 \\
 & QWD $-$ Trunc. & 100 & -1.0 & -1.7, -0.3 & 0/0 & -1.77 & 0/0 \\
 & QWD $-$ CLV-QF & 25 & 3.8 & 1.4, 5.6 & 0/0 & -2.13 & 0/0 \\
 & QWD $-$ CLV-QF & 100 & -3.0 & -3.6, -2.2 & 0/0 & -1.77 & 0/0 \\
\bottomrule
\end{tabular}

\end{table}

Figure~\ref{fig:pareto} plots queue fidelity against measured scoring cost,
Fig.~\ref{fig:capacity} repeats the size comparison at each capacity,
Table~\ref{tab:contrasts} gives paired contrasts, and Table~\ref{tab:business} gives recall.

\textbf{Distillation leads in the small-model benchmark.} At 25 trees a student
distilled from the teacher margin keeps more of the queue than the benchmark subsets of the
teacher's own trees, on both datasets and both chronological origins. On IEEE-CIS at
$q=1\%$, QWD keeps 88.2\% of the queue with 25 trees,
against 85.7\% for plain distillation, 84.4\% for CLEaVER-QF, and 84.0\% for
truncation. Its advantage over truncation and CLEaVER-QF holds for every student seed;
over plain distillation it is positive for every seed and significant for two.
On ULB at $q=0.5\%$, QWD keeps 73.9\% with 25 trees against 72.4\% (plain), 70.0\%
(CLEaVER-QF), and 60.8\% (truncation). Both students beat truncation for every seed,
but neither student has a consistent QF advantage: their difference changes sign
across seeds. On ULB no recall contrast is significant: at 25 trees the students
even catch about two frauds fewer than truncation on average ($-2.1$ and $-2.5$ points),
although they keep 12--13 more points of its queue. The lead also shrinks with size. At
100 trees on IEEE-CIS, QWD's lead is at most 1.9 points and, against plain
distillation, significant for no seed; on ULB plain distillation beats QWD for every
seed (significantly for one). Across all 32 combinations of capacity and
size up to 100 trees, a distilled student is best in 28 (Fig.~\ref{fig:capacity}).
Two exceptions are IEEE-CIS near-ties within 0.4 points; the other two are ULB at
$q=0.25\%$, where truncation leads with 50 and 100 trees.

The selection window chose $\lambda=10$ at every capacity on both
datasets. At 25 trees, $\lambda=0$, 10, and 100 keep 85.7, 88.2, and 84.8\% of the
IEEE-CIS queue and 72.4, 73.9, and 64.3\% of the ULB queue. A heavy weight is worse than
$\lambda=10$ at every size on both datasets at the main capacity. A plausible,
untested reason is that a loss concentrated too strongly on the boundary region leaves
the rest of the window poorly ordered. On ULB from 50 trees on, even $\lambda=10$
falls behind plain distillation. Queue weighting helps small models but cannot
replace fitting scores across the full window.

\textbf{The teacher's own trees lead at moderate compression.} From 200 trees upward
the students saturate: at 400 trees plain distillation keeps 79.0--92.1\% of the queue
across the four settings (two datasets, two origins), and QWD 78.8--93.3\%. Models
that keep the teacher's trees, or retrain from scratch, keep improving. At 400 trees
the best model is CLEaVER-QF (96.5\%) or small from scratch (96.1\%) on IEEE-CIS, and
truncation or CLEaVER-QF (both 90.8\%) on ULB. The crossover lies between 100 and 200
trees. Method choice therefore depends on the available scoring budget.

\textbf{A ranking objective on labels is not a queue objective.} CLEaVER-NDCG
optimizes how well frauds are ranked near the queue depth, as CLEaVER optimizes
NDCG@10 for search~\cite{lucchese2016cleaver}. It preserves the teacher's queue less well than CLEaVER-QF at
every size on both origins. At 400 trees on IEEE-CIS it keeps 89.8\%, against 96.5\% for
CLEaVER-QF. With label-based
quality the line search reweights trees freely, and up to 100 trees CLEaVER-NDCG
changes 12--14\% of IEEE-CIS labels. Changing only the quality measure to QF makes
CLEaVER best or within 0.2 points of the best for first-origin models with at least 200 trees.

\textbf{Optimizing a global objective does not preserve the queue.}
AUC-greedy tree selection is the weakest queue-agnostic method on IEEE-CIS up
to 200 trees (80.8\% at 100 trees against 89.4\% for truncation). On ULB its
fidelity plateaus near 65\%. Like CLEaVER-NDCG, it has low class agreement on IEEE-CIS
(0.84--0.90), because a subset chosen for label ranking shifts the margin scale.

\begin{table}[t]
\centering
\caption{Second chronological origin: mean test QF (\%) at the main capacity.
IEEE-CIS trains on days 30--120 and tests on days 150--182.
ULB uses an earlier test window with 38 frauds. Plain dist. denotes plain
distillation; Scratch denotes the small model trained from scratch.}
\label{tab:fold2}
\scriptsize
\setlength{\tabcolsep}{2.5pt}
\begin{tabular}{lrrrrrrrr}
\toprule
 & \multicolumn{4}{c}{IEEE-CIS} & \multicolumn{4}{c}{ULB} \\
\cmidrule(lr){2-5}\cmidrule(lr){6-9}
$k$ & 10 & 25 & 100 & 400 & 10 & 25 & 100 & 400 \\
\midrule
QWD & 84.8 & 87.9 & 91.7 & 93.3 & 66.2 & 71.8 & 76.6 & 78.8 \\
Plain dist. & 84.3 & 86.8 & 91.1 & 92.1 & 59.7 & 70.1 & 77.9 & 79.0 \\
Truncation & 81.6 & 83.9 & 87.6 & 94.6 & 31.8 & 60.7 & 73.8 & 91.6 \\
Scratch & 78.3 & 81.7 & 88.5 & 95.6 & 46.4 & 50.6 & 67.6 & 79.6 \\
QFS & 79.5 & 81.3 & 89.2 & 93.2 & 66.7 & 70.1 & 73.8 & 78.5 \\
AUC-greedy & 60.5 & 66.6 & 75.9 & 85.4 & 55.9 & 57.0 & 61.5 & 69.6 \\
CLEaVER-QF & 79.0 & 84.4 & 89.5 & 94.7 & 61.7 & 67.3 & 76.6 & 82.2 \\
CLEaVER-NDCG & 40.9 & 56.2 & 80.8 & 89.6 & 28.0 & 62.1 & 69.6 & 74.8 \\
\bottomrule
\end{tabular}

\end{table}

\textbf{A complementary temporal check.} Table~\ref{tab:fold2} repeats the
main-capacity grid on the second chronological split, whose windows overlap with
the first (Section~\ref{sec:setup}). Among these benchmark methods, QWD is best on IEEE-CIS from 10
to 100 trees (84.8--91.7\%), and small from scratch is best at 200 and 400 trees
(93.6\%, 95.6\%). On ULB, QWD is best at 25 trees, plain distillation at 50 and 100,
and truncation at 200 and 400 (91.6\% at 400). The one reversal is at 10 trees on ULB,
where QFS exceeds QWD (66.7\% against 66.2\%). CLEaVER-QF trails
the best 400-tree model by 0.9 points on IEEE-CIS and by 9.4 points on ULB.
These rankings exclude the ablation variants: on the second ULB origin at 25 trees,
exact-QF forward selection reaches 73.8\% QF, exceeding the 71.8\% mean for QWD.

\subsection{Where the queue changes}

\begin{table}[t]
\centering
\caption{Cases exchanged between teacher and compressed queues (test window,
main capacity, seed 0). Teacher ranks are normalized by $|Q|$, so 1 marks the
queue boundary. ``out'' denotes removed cases and ``in'' denotes added cases,
with fraud counts shown in the final column. Med. and p90 denote the median and
90th percentile; Trunc. and Distill. denote truncation and plain distillation.}
\label{tab:swaps}
\scriptsize
\setlength{\tabcolsep}{1.9pt}
\begin{tabular}{llrrrrrr}
\toprule
 & & & & \multicolumn{3}{c}{Teacher rank / $|Q|$} & Frauds \\
\cmidrule(lr){5-7}
Data & Method & $k$ & Swapped & out, med. & in, med. & in, p90 & out/in \\
\midrule
\multirow{8}{*}{IEEE-CIS} & Trunc. & 25 & 281 & 0.84 & 1.26 & 2.3 & 238/128 \\
 & QFS & 25 & 335 & 0.81 & 1.37 & 12.3 & 289/139 \\
 & Distill. & 25 & 266 & 0.85 & 1.22 & 2.4 & 218/141 \\
 & QWD & 25 & 198 & 0.88 & 1.17 & 1.7 & 160/126 \\
 & Trunc. & 100 & 186 & 0.88 & 1.16 & 1.6 & 159/106 \\
 & QFS & 100 & 246 & 0.85 & 1.19 & 2.0 & 210/128 \\
 & Distill. & 100 & 171 & 0.89 & 1.15 & 1.7 & 133/91 \\
 & QWD & 100 & 167 & 0.91 & 1.14 & 1.9 & 131/92 \\
\midrule
\multirow{8}{*}{ULB} & Trunc. & 25 & 140 & 0.72 & 3.52 & 17.3 & 1/1 \\
 & QFS & 25 & 125 & 0.74 & 2.09 & 4.2 & 1/1 \\
 & Distill. & 25 & 93 & 0.79 & 1.41 & 3.4 & 2/1 \\
 & QWD & 25 & 102 & 0.79 & 1.69 & 4.7 & 2/0 \\
 & Trunc. & 100 & 84 & 0.81 & 1.60 & 3.2 & 1/1 \\
 & QFS & 100 & 95 & 0.82 & 1.68 & 3.5 & 1/1 \\
 & Distill. & 100 & 69 & 0.81 & 1.33 & 2.0 & 1/0 \\
 & QWD & 100 & 85 & 0.83 & 1.41 & 2.7 & 2/0 \\
\bottomrule
\end{tabular}

\end{table}

Table~\ref{tab:swaps} locates the swapped cases. Dropped cases come from the bottom
of the teacher's queue: their median teacher rank is 0.72--0.91 of the queue size,
and on IEEE-CIS at 100 trees at most 6\% of them come from its top half. Added cases come
from just below the boundary: the median is 1.14--1.37 queue sizes on IEEE-CIS.
Queue churn is therefore mostly a boundary phenomenon, consistent with the
benefit of boundary weighting at small sizes. Truncation to 25 trees on ULB, however, adds
cases from as deep as 17 queue sizes below the boundary (90th percentile), and QFS
does the same on IEEE-CIS (12 queue sizes).

The labels distinguish lost frauds from changes among legitimate cases. On IEEE-CIS, where 88\% of the teacher's 1\% queue
is fraud, most dropped cases are frauds and fewer frauds come in: truncation to 25 trees
drops 238 and adds 128. On ULB, where the 0.5\% queue is 22\% fraud, truncation
exchanges one fraud for another. \mbox{All other exchanged transactions are legitimate.}

\subsection{Queue-optimized selection can transfer poorly}

\begin{table*}[t]
\centering
\caption{Queue fidelity (\%) on the selection window / test window at the
main capacity (mean over seeds). QFS, QWD's $\lambda$, the re-weighting, and CLEaVER
are fitted on the selection window.}
\label{tab:seltest}
\footnotesize
\begin{tabular}{lcccccc}
\toprule
 & \multicolumn{3}{c}{IEEE-CIS, $q=1.0\%$} & \multicolumn{3}{c}{ULB, $q=0.5\%$} \\
\cmidrule(lr){2-4}\cmidrule(lr){5-7}
Method & $k=10$ & $k=100$ & $k=400$ & $k=10$ & $k=100$ & $k=400$ \\
\midrule
QFS & 81.8/79.0 & 88.1/85.6 & 93.1/90.9 & 66.5/64.1 & 83.6/75.2 & 88.3/79.3 \\
QWD & 84.8/83.1 & 91.5/90.7 & 93.3/92.6 & 63.6/68.5 & 73.2/75.4 & 80.1/82.0 \\
Truncation & 82.1/81.3 & 87.9/89.4 & 95.4/95.7 & 36.9/51.5 & 70.1/76.5 & 89.7/90.8 \\
Small from scratch & 76.7/74.1 & 87.3/87.5 & 94.9/96.1 & 52.2/52.5 & 61.7/64.8 & 77.7/79.0 \\
AUC-greedy & 72.3/71.8 & 80.0/80.8 & 91.4/92.6 & 55.5/61.6 & 59.5/67.0 & 56.5/64.8 \\
Plain distillation & 82.5/83.2 & 89.9/89.8 & 91.2/90.7 & 62.9/65.8 & 75.5/79.5 & 78.8/82.7 \\
CLEaVER-QF & 83.2/82.2 & 89.4/90.2 & 95.5/96.5 & 60.3/59.9 & 74.8/78.4 & 90.2/90.8 \\
QFS + re-weighting & 78.5/77.2 & 83.2/80.5 & 88.8/86.5 & 2.8/3.4 & 35.2/39.4 & 55.8/60.2 \\
CLEaVER-NDCG & 76.3/76.8 & 89.0/89.9 & 86.6/89.8 & 41.6/45.9 & 67.8/73.9 & 81.3/84.6 \\
\midrule
Teacher, other seed (mean of 9) & \multicolumn{3}{c}{96.0/96.8 (1{,}000 trees)} & \multicolumn{3}{c}{82.7/87.1 (1{,}000 trees)} \\
\bottomrule
\end{tabular}

\end{table*}

\begin{table}[t]
\centering
\caption{Controlled ablation at the main capacity (seed 0, mean over sizes). I1/I2,
U1/U2: IEEE-CIS and ULB, first and second origin. ``Half'': fitted on the first half of the
selection window. Excess drop: selection QF minus test QF, minus the same for truncation
(points). $^\ast$Fitted on the whole selection window, so its selection QF is in-sample.
$^\ddagger$The CLEaVER-QF of the main results.}
\label{tab:ablation}
\scriptsize
\setlength{\tabcolsep}{2.2pt}
\begin{tabular}{lrrrrrrrr}
\toprule
 & \multicolumn{4}{c}{Test QF (\%)} & \multicolumn{4}{c}{Excess drop (pp)} \\
\cmidrule(lr){2-5}\cmidrule(lr){6-9}
Variant & I1 & I2 & U1 & U2 & I1 & I2 & U1 & U2 \\
\midrule
Truncation & 88.2 & 87.3 & 72.2 & 68.3 & 0.0 & 0.0 & 0.0 & 0.0 \\
QFS (surrogate, region)$^\ast$ & 84.6 & 87.4 & 71.7 & 72.3 & 2.3 & 2.4 & 13.6 & 4.8 \\
Forward, exact QF, full$^\ast$ & 88.5 & 89.1 & 74.7 & 78.6 & 4.1 & 3.7 & 13.2 & 1.5 \\
Forward, exact QF, half & 89.2 & 84.3 & 77.8 & 80.0 & -0.1 & 3.7 & 6.6 & -5.8 \\
Prune, exact QF, half & 88.4 & 87.8 & 73.0 & 72.0 & 0.0 & -0.1 & 1.6 & -3.0 \\
\quad + line search & 89.3 & 87.4 & 76.6 & 73.4 & 0.0 & 1.5 & 4.6 & -2.6 \\
\quad + held-out stop$^\ddagger$ & 89.3 & 87.6 & 76.3 & 74.0 & 0.0 & 1.0 & 3.6 & -3.0 \\
\bottomrule
\end{tabular}

\end{table}

QFS optimizes a surrogate for queue overlap. On ULB it has the highest
selection-window QF among the main benchmark methods at every size up
to 200 trees (Table~\ref{tab:seltest}). On the later test window, however, it
beats truncation only up to 50 trees, trails both distillation variants at
every size, and at 400 trees falls well below truncation (79.3\% against 90.8\%). On
IEEE-CIS, QFS is below truncation on the test window at every size. The selected trees
encode which transactions were in that window's queue, and this does not carry
over. We cannot separate window-specific fitting from temporal distribution shift
as explanations for this poor transfer.

The second origin shows a similar drop (Table~\ref{tab:ablation}). CLEaVER-QF, which
targets the same quantity, drops less and keeps more of the test queue, but it differs from
QFS in several ways at once. Within the pruning variants, we hold the exact-$K$ QF
objective, tuning rows, and size fixed and vary reweighting and held-out stopping.
Without held-out stopping, test QF moves by $-1.1$ to $+2.8$ points, except for one 6.5-point
loss it prevents (second ULB origin, 200 trees). Re-weighting raises test QF at small sizes
on ULB (by up to 9.8 points) but not consistently on IEEE-CIS. Search direction and the rows fitted have no consistent effect: forward selection on
the tuning half has the highest mean test QF on both ULB splits but the lowest on the second
IEEE-CIS origin. Forward selection with exact QF on
the whole selection window beats sampled-region QFS on the test window at every
size on the first origin (by 0.8--7.3 points) and at every size but 10 trees on the second
(by up to 12.6 points). This comparison changes both the objective and the rows used
to evaluate it. Table~\ref{tab:ablation} has neither a smooth-surrogate/full-window
cell nor an exact-QF/sampled-region cell, so objective and row-coverage effects are
not separately identified. It does show that poor transfer is not inevitable when
tree selection targets the teacher's queue; a full $2\times2$ factorial ablation is
needed for a mechanism claim.
In-sample scoring on the selection window exaggerates this drop, so we compare test QF.

Re-weighting the QFS trees by ridge regression lowers test QF on both
datasets. On IEEE-CIS at $q=2\%$, its fidelity decreases as trees are added
(from 50.1\% at 10 trees to 39.8\% at 400). The fit sees only the teacher's top $5K$ rows, so nothing
constrains the scores of the rest of the window, and transactions below that region can
enter the queue. This explanation remains to be tested.

\subsection{A daily view}

Daily queues can differ from a pooled test queue. Rebuilding IEEE-CIS's 1\% queue
each day (about 28 cases) increases churn: at 25 trees, truncation changes 23\% of a
day's queue on average and 61\% on the worst day; QWD changes 17\%. At 100 trees,
QWD reaches the lowest seed-retrained teacher on 22 of 62 days, plain distillation
on 18, truncation on 10, and QFS on 6; none reaches the retraining range in any
7-day rolling window. Synchronized drops mark days with a harder queue boundary.
Because 1\% lets $K$ vary with volume, fixed-headcount staffing remains untested and
requires rebuilding daily queues from the original scores.

\subsection{Fraud utility and scoring cost}

\begin{table*}[t]
\centering
\caption{Operating points on the test window at the main capacity. For stochastic
methods, QF is the mean [minimum, maximum] over three seeds and $\Delta$Rec.\ is the
three-seed mean; deterministic truncation and CLEaVER-QF appear once. The p99 column
is the warm-cache C microbenchmark of a seed-0 fitted model. The 1{,}000-tree
teachers have p99 latencies of 130.4\,$\mu$s (IEEE-CIS) and 117.0\,$\mu$s (ULB).}
\label{tab:business}
\scriptsize
\setlength{\tabcolsep}{3pt}
\begin{tabular}{rlrllrll}
\toprule
 & & \multicolumn{3}{c}{IEEE-CIS, $q=1.0\%$} & \multicolumn{3}{c}{ULB, $q=0.5\%$} \\
\cmidrule(lr){3-5}\cmidrule(lr){6-8}
$k$ & Method & p99 ($\mu$s) & QF mean [range] & mean $\Delta$Rec. (pp) & p99 ($\mu$s) & QF mean [range] & mean $\Delta$Rec. (pp) \\
\midrule
\multirow{7}{*}{25} & QFS & 2.4 & 80.7 [79.5, 81.6] & -2.4 & 2.1 & 66.7 [65.0, 69.5] & -1.1 \\
 & QWD & 3.4 & 88.2 [87.7, 88.8] & -0.9 & 2.1 & 73.9 [71.4, 75.6] & -2.1 \\
 & Truncation & 2.6 & 84.0 & -1.8 & 2.0 & 60.8 & 0.0 \\
 & Small from scratch & 2.7 & 79.4 [78.2, 81.3] & -2.5 & 2.0 & 56.2 [52.1, 59.4] & -4.6 \\
 & AUC-greedy & 2.8 & 73.6 [72.4, 74.6] & -3.0 & 2.2 & 61.8 [60.5, 64.1] & -0.7 \\
 & Plain distillation & 3.3 & 85.7 [84.9, 86.9] & -1.1 & 2.3 & 72.4 [68.9, 74.2] & -2.5 \\
 & CLEaVER-QF & 2.7 & 84.4 & -1.8 & 2.0 & 70.0 & 0.0 \\
\midrule
\multirow{7}{*}{100} & QFS & 9.0 & 85.6 [82.8, 88.0] & -1.4 & 19.1 & 75.2 [73.4, 77.3] & 0.0 \\
 & QWD & 28.5 & 90.7 [90.2, 91.4] & -0.6 & 25.1 & 75.4 [74.8, 76.2] & -1.8 \\
 & Truncation & 10.1 & 89.4 & -0.9 & 22.8 & 76.5 & 0.0 \\
 & Small from scratch & 24.6 & 87.5 [86.9, 88.0] & -0.9 & 20.9 & 64.8 [61.1, 68.9] & -3.2 \\
 & AUC-greedy & 9.5 & 80.8 [79.7, 81.7] & -1.4 & 9.7 & 67.0 [65.8, 68.3] & -1.4 \\
 & Plain distillation & 28.3 & 89.8 [89.0, 90.3] & -0.6 & 26.5 & 79.5 [78.7, 80.7] & -1.8 \\
 & CLEaVER-QF & 9.9 & 90.2 & -0.8 & 11.6 & 78.4 & 0.0 \\
\bottomrule
\end{tabular}

\end{table*}

Table~\ref{tab:business} reports queue overlap, recall change, and scoring cost.
Compression reduces p99 latency to 2.0--3.4\,$\mu$s for 25-tree models, versus
117.0--130.4\,$\mu$s for the teachers; median latency falls from
66.7--82.5\,$\mu$s to 1.3--2.3\,$\mu$s.

The effect on fraud detection depends on which cases change. On
IEEE-CIS, truncation to 100 trees changes 10.6\% of the
queue and costs 0.9 points of recall (95\% block-bootstrap interval $-1.5$ to $-0.5$)
and 3.0 points of precision ($-4.9$ to $-1.8$), as well as 2.6 points of captured
fraud value.
QWD at 25 trees loses 0.9 points of recall on average (three-seed range $-1.2$ to
$-0.6$) at a p99 latency about 39 times lower than the teacher's. Longer blocks
(3 or 7 days; 60 or 120 minutes) change QF interval widths by at most 1.6 points
on IEEE-CIS and 2.0 points on ULB.

On ULB, recall is unchanged for deterministic truncation at both 25 and 100 trees, even
though 23.5--39.2\% of the queue changes. The compressed queue holds as many frauds
as the teacher's, though not necessarily the same ones (Table~\ref{tab:swaps}), and most
swapped cases are legitimate transactions. The paired ULB recall contrasts at
these sizes have no intervals excluding zero (Table~\ref{tab:contrasts}); this is
not a non-inferiority result, and one fraud moves recall by 1.06 points. On ULB, then, queue
churn is a change in which transactions are reviewed, not demonstrated harm.
Transaction overlap does not measure customer-level impact or analyst time and
financial costs; the datasets contain none of these outcomes.

The cost grows with capacity on IEEE-CIS (test window, $k=100$, mean over seeds). At $q=0.5\%$
the queue is almost all fraud with high margins, and 100-tree truncation costs 0.3
points of recall. At $q=5\%$ the queue reaches into the uncertain region: truncation
costs 6.2 points of recall and 7.8 points of captured value, while QWD costs 2.3 and
2.9. The larger the review capacity, the more the choice of compressor matters for
fraud caught. On ULB the recall deltas stay within two frauds at every capacity,
but with so few frauds a single missed high-value case moves captured value by up
to 5.9 points.

Offline cost is modest (median over fits): a student trains in 1--7\,s, CLEaVER needs
4--38\,s per size, and a greedy QFS or AUC path takes 2--6 minutes but yields every $k$ at
once; truncation needs no fitting.

\subsection{Exploratory model-selection analysis}

\begin{table}[t]
\centering
\caption{Test-window QF differences at the main capacity: QF-aware minus
conventional choice (points). ``='' marks unchanged choices. $^*$ denotes a
paired pointwise 95\% interval excluding zero, without multiplicity correction.
$^\dagger$ denotes recall non-inferiority not established.}
\label{tab:selection}
\scriptsize
\setlength{\tabcolsep}{2.2pt}
\begin{tabular}{llrrrrrr}
\toprule
 & & \multicolumn{6}{c}{Size budget $k\le$} \\
\cmidrule(lr){3-8}
Data, origin & Conventional rule & 10 & 25 & 50 & 100 & 200 & 400 \\
\midrule
\multirow{2}{*}{IEEE-CIS, 1st} & Recall@$q$ & = & = & 0.3 & 3.7* & -0.8 & 2.7* \\
 & AUC & = & = & 5.4* & 3.7* & -0.8 & -0.5 \\
\midrule
\multirow{2}{*}{IEEE-CIS, 2nd} & Recall@$q$ & 3.6* & = & = & 1.4 & -0.3 & = \\
 & AUC & 1.8 & 5.5* & 5.3* & 2.2* & -0.2 & 0.0 \\
\midrule
\multirow{2}{*}{ULB, 1st} & Recall@$q$ & 0.8 & = & = & 3.9 & -1.4$^\dagger$ & 10.9* \\
 & AUC & 18.2*$^\dagger$ & 23.0*$^\dagger$ & -3.4 & 2.2$^\dagger$ & 2.0$^\dagger$ & 14.3* \\
\midrule
\multirow{2}{*}{ULB, 2nd} & Recall@$q$ & 5.6$^\dagger$ & 7.9* & 11.2*$^\dagger$ & 11.2*$^\dagger$ & 10.3*$^\dagger$ & 16.4*$^\dagger$ \\
 & AUC & 5.6$^\dagger$ & 7.9* & 11.2*$^\dagger$ & 11.2*$^\dagger$ & 10.3*$^\dagger$ & 16.4*$^\dagger$ \\
\bottomrule
\end{tabular}

\end{table}

The results so far show that queues change, not that measuring QF leads to better
choices. We therefore compared selection rules fixed before any outcome was computed;
because the test windows had been inspected earlier, the comparison is exploratory. The
candidates are truncation, small from scratch, plain distillation, and QWD, at every
size and seed. Their tree parameters use training data only, but QWD's $\lambda$
was chosen on the selection window, so its selection metrics are not untouched
out-of-sample estimates. Within a size budget, a
conventional rule picks the candidate with the highest selection-window Recall@$q$ or
AUC. The QF-aware rule keeps the candidates whose Recall@$q$ is within one point (or one
fraud, if larger) of the best and picks the one with the highest QF. We evaluate the frozen choices
on the later test window with paired block-bootstrap intervals, and call the QF-aware
choice non-inferior to the conventional choice when
\begin{equation}
L_{0.95}(\Delta R)>-\delta,\qquad \delta=\max(1,100/P_{\mathrm{test}}),
\end{equation}
where $\Delta R=R_{\mathrm{QF\mbox{-}aware}}-R_{\mathrm{conv}}$,
recall and the margin are in pp, and $P_{\mathrm{test}}$ counts test frauds.
$L_{0.95}$ is the lower endpoint of the paired 95\% percentile interval. The
comparator is the conventional choice, not the teacher. Against the AUC rule, this changes both the recall constraint and the QF objective,
rather than isolating QF alone.

Table~\ref{tab:selection} shows the outcome. The QF-aware rule chose a different model
in 39 of 48 comparisons. Test QF was significantly higher in 22, by up to 23 points,
and never significantly lower (seven point estimates were negative, down to $-3.4$);
recall was never significantly lower. These dependent, pointwise intervals have no
multiplicity correction. Recall non-inferiority held in all 17 differing IEEE-CIS
comparisons but only 7 of 22 on ULB, where one fraud moves recall by 1.1--2.6 points;
a non-significant loss does not establish non-inferiority. The QF-aware rule chose a
larger model in 16 of 39 changed cases. On the second ULB origin, both conventional
rules chose the same 10-tree model at every budget. QF is most useful when conventional
metrics cannot separate candidates, but extra cost remains a deployment choice.

\section{Discussion and Related Work}

\textbf{Class fidelity versus queue fidelity.} Born-again tree ensembles
reproduce an ensemble's class decisions with a single
tree~\cite{vidal2020bornagain}. Preserving class decisions does not fix score order
within a class. Functionally Identical Pruning of Ensembles (FIPE)
prunes and reweights trees with class-equivalence guarantees on every
input~\cite{emine2024fipe}. Exact raw-score preservation with the same tie rule
would preserve queue membership; class equivalence alone gives no such guarantee.

PINE limits equivalence to a region calibrated by split conformal
prediction~\cite{yajima2026pine}. Its guarantee, too, concerns predicted classes rather
than queue membership.

\textbf{Accuracy, ranking, and workload.} Level-wise Optimization and Pruning (LOP)
combines tree removal with
level-wise leaf optimization to retain predictive performance~\cite{devos2025lop}.
That objective concerns accuracy rather than a particular teacher's queue.
Class-aware ordering-based pruning addresses imbalanced
classification~\cite{galar2016ordering}, again without targeting teacher-queue identity.
Ranking-aware compression predates this study: CLEaVER's
NDCG objective rewards relevant documents near the top of a ranking.
Our evaluation asks whether compressed models \mbox{retain the same cases for human review.}

\textbf{Interpreting queue fidelity.} QF needs no
labels and costs one sort per window. It detects changes in the review workload
that label agreement misses, and that AUC can understate (Fig.~\ref{fig:degeneracy}),
for a structural reason: those metrics test a different boundary
(Table~\ref{tab:boundary}). Interpret QF against the retraining reference. On ULB even
an uncompressed retrain changes 11--15\% of the queue, so a stricter acceptance
threshold would reject retraining itself. Predictive churn concerns changed
individual decisions after model updates~\cite{watsondaniels2024churn};
queue churn applies this perspective to the cases assigned for review.

\textbf{A deployment protocol.} Our results suggest a procedure for
compressing models under investigator-budget constraints, as motivated by
operational fraud evaluation~\cite{dalpozzolo2018realistic}:
\begin{enumerate}
  \item Fix $q$ from staffing and locate its boundary on recent data.
  \item Retrain the full model with other seeds; use their QF range as context,
  not an acceptance threshold.
  \item Compare distillation, retained trees, and small retrained models at measured
  latency; equal tree counts need not cost the same.
  \item Predefine Recall@$q$, captured-value, latency, and QF limits, then test all
  four with paired intervals on untouched acceptance data.
\end{enumerate}

\textbf{What the negative results share.} AUC-greedy selection optimizes AUC over the
whole window; CLEaVER-NDCG rewards any fraud near the top, not teacher-queue identity.
Both can shift the margin scale and reorder the queue. QFS targets that queue through
a smooth surrogate on sampled boundary rows. Full-window exact-QF selection transfers
better, but objective and sampling effects remain confounded. Better-transferring
methods fit the score distribution, retain leading trees, or optimize exact QF on
every selection row.

\textbf{Threats to validity.}
\emph{Data.} ULB spans two days, has PCA features fitted upstream on an unknown
population, and has only 94 and 38 test frauds (1.06- and 2.6-pp recall steps);
one case can reverse an ordering. IEEE-CIS covers six months from one source. The
origins overlap and are not independent; most sweeps and daily analysis cover only
the first. We do not simulate label delays, investigator feedback, or interventions.
Daily capacity is proportional, not a fixed staffing count, and exploratory selection
requires confirmation on a third, untouched period.
\emph{Model.} We compress one teacher configuration (1{,}000 trees, 31 leaves);
the nine retrains vary only the seed. Other sizes, shapes, or regularization may
behave differently. Compression inherits teacher staleness; cadence is untested.
\emph{Baselines.} FIPE requires a commercial mixed-integer linear programming
(MILP) solver; LOP's public core is a Linux/Python 3.10 binary unavailable on our
machine. Neither was evaluated. CLEaVER is our reimplementation and may differ
from its authors' code.
\emph{Measurement.} Intervals condition on fitted models; the retraining range
uses one configuration. Prior test inspection makes selection exploratory.

\begin{samepage}
\section{Conclusion}

Compressing a fraud model can change many review cases while preserving almost all
predicted labels. Distillation generally retained more cases at small sizes;
retained trees or small retrained models led at larger sizes. In exploratory,
pointwise comparisons, QF-aware selection often improved later-window overlap,
but 16 of its 39 changed choices used a larger model; recall non-inferiority held
in 17/17 changed IEEE-CIS comparisons but only 7/22 on ULB. Compression should be
judged by retained cases, fraud recall, and scoring cost, against retraining variation.
\end{samepage}

\clearpage
\bibliographystyle{IEEEtran}
\bibliography{references}

\end{document}